\documentclass{article}
\usepackage[T1]{fontenc}
\usepackage{microtype}
\usepackage{graphicx}
\usepackage{array}
\usepackage{booktabs}
\usepackage{multirow}
\usepackage{hyperref}

\usepackage[preprint]{icml2027}
\hypersetup{pdfsubject={Tangent policy optimization for four-bit diffusion reinforcement learning}}
\makeatletter
\renewcommand{\printAffiliationsAndNotice}[1]{\global\icml@noticeprintedtrue}
\makeatother
\usepackage{amsmath,amssymb,amsthm,mathtools}
\newcommand{\E}{\mathbb{E}}
\newcommand{\N}{\mathcal{N}}
\newcommand{\R}{\mathbb{R}}
\newcommand{\sg}{\operatorname{sg}}
\newcommand{\MS}{\operatorname{MS}}
\newcommand{\clip}{\epsilon}
\newcommand{\stegrad}{\widetilde\nabla}
\newtheorem{lemma}{Lemma}
\newtheorem{proposition}{Proposition}
\icmltitlerunning{TanPPO: 4-Bit Reinforcement Learning for Diffusion Models}
\begin{document}
\twocolumn[
\icmltitle{TanPPO: 4-Bit Reinforcement Learning\texorpdfstring{\\}{ }for Diffusion Models}
\begin{center}
{\bf Darius O. Simon}$^{1}$\quad {\bf Kai Jiang}$^{1}$\quad {\bf Yang Ouyang}$^{1}$\quad {\bf Ethan Liang Rong}$^{2}$\quad {\bf Jianfei Chen}$^{1}$\\
{\small $^{1}$Tsinghua University\qquad $^{2}$Peking University}
\end{center}
\icmlkeywords{Diffusion Models, Reinforcement Learning, Quantization, Policy Optimization}
\vskip 0.24in
]
\printAffiliationsAndNotice{}

\begin{abstract}
Four-bit inference makes diffusion generation fast, yet policy optimization stalls or degrades the generator when both rollout and training forwards run in four-bit weights and activations. Matching precision removes discrepancy at the rollout parameters, but fails once optimization begins. Small continuous adapter updates push activations across four-bit rounding thresholds, turning finite differences in the likelihood ratio, score gradient, and reference penalty into discrete jumps amplified at low noise. At the same time, Gaussian transition scores concentrate gradient weight onto late denoising steps where four-bit straight-through gradients lose alignment with higher precision. We introduce TanPPO to address both obstacles. TanPPO measures policy updates through a directional score derivative in continuous adapter space, regularizes adapter outputs in the same forward pass, and shifts schedule weight toward earlier denoising steps. On 7B Qwen-Image-2.1-Turbo and 5B Wan2.2-TI2V video executing physical NVFP4 kernels with merged adapters, TanPPO matches BF16 reward gains while accelerating rollouts by up to $2.55\times$ and full training epochs by up to $1.88\times$. Controlled multi-reward experiments on SD3.5-Medium isolate each component and verify direct four-bit deployment.
\end{abstract}

\section{Introduction}
\label{sec:intro}

During reinforcement learning, a quantized diffusion denoiser must do two different things: generate useful trajectories, and measure how a small parameter update changed the policy. Inference quantization methods solve the first problem \citep{li2025svdquant,ashkboos2024quarot}. Policy optimization requires the second. Accurate individual predictions do not guarantee that subtracting two separately rounded forward passes will faithfully reflect a small continuous update.

\begin{figure}[t]
\centering
\includegraphics[width=\columnwidth]{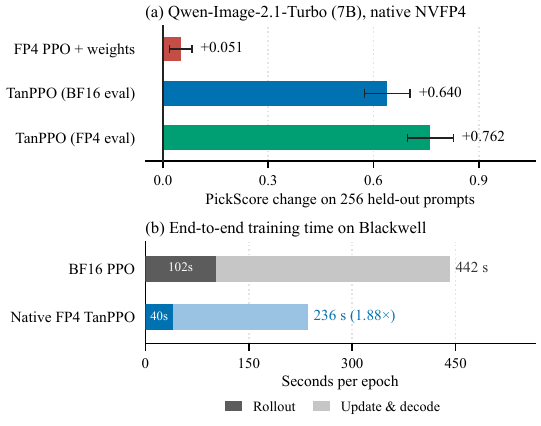}
\caption{Native NVFP4 reinforcement learning on Qwen-Image-2.1-Turbo (7B) on RTX Blackwell. (a) Held-out 256-prompt PickScore change ($\pm$ paired SE) with merged W4A4 projections: weighted FP4 PPO stalls, whereas TanPPO learns over 30 epochs and retains its gain in native FP4. (b) Mean epoch wall-clock time split into rollouts and policy updates plus decoding.}
\label{fig:result}
\end{figure}

Online diffusion RL relies repeatedly on that second operation. In DDPO and Flow-GRPO, the denoiser samples trajectories, queries a black-box reward, and rescores transitions to update the policy \citep{black2024ddpo,liu2025flowgrpo,xue2025dancegrpo}. Executing both rollout and training forwards in four-bit weights and activations (W4A4) lets post-training run directly on four-bit inference kernels without BF16 trajectory regeneration or differentiable-reward restrictions.

In practice, dropping a W4A4 denoiser into PPO stalls learning or degrades the generator. On 7B Qwen-Image-2.1-Turbo executing physical NVFP4 matrix products with merged adapters on Blackwell (Figure~\ref{fig:result}), standard FP4 PPO barely moves held-out PickScore despite Hadamard rotation and stabilized timestep weights. TanPPO learns steadily over 30 epochs, retains its gain in native FP4, and accelerates rollouts by $2.55\times$ ($102$ to $40$~s) and epochs by $1.88\times$ ($442$ to $236$~s). Under classifier-free guidance on SD3.5-Medium, weighted FP4 PPO loses over two PickScore points while TanPPO matches BF16.

This failure is not rollout--trainer precision mismatch. Using the identical W4A4 forward map in both phases eliminates discrepancy on an epoch's first optimizer step, yet breaks once parameters move. Tiny continuous adapter steps push activations across four-bit rounding thresholds, producing squared output jumps that scale linearly rather than quadratically with step size. Dividing by narrow late-step variances corrupts three forward differences at once: the likelihood ratio, score gradient, and two-pass reference penalty. Meanwhile, Gaussian transition scores place over $90\%$ of unweighted squared schedule gain on final steps where W4A4 backward passes lose BF16 alignment.

TanPPO removes quantized forward differences by measuring updates in continuous adapter space and reweighting the denoising schedule. Because master LoRA weights reside in FP32, their displacement from the rollout policy is exact. Rather than subtract rounded forwards, TanPPO differentiates a linear noise-projection score, projects that gradient onto the FP32 displacement to gate step size, regularizes adapter outputs in the same pass, and cancels late-step score amplification.

Across 7B Qwen-Image-2.1-Turbo and 5B Wan2.2-TI2V video, native merged NVFP4 TanPPO matches BF16 reward gains with physical Blackwell training and inference speedups. On 2.5B guided SD3.5-Medium, multi-reward controls isolate update fidelity, schedule alignment, local regularization, and rollout-reuse gating across NVFP4 and OCP MXFP4. All block linear projections execute W4A4 in rollouts, training forwards, and four-bit deployment, while attention dot products, normalizations, decoding, backward passes, and master adapters remain in higher precision.

\section{Why Equal-Precision FP4 Breaks PPO}
\label{sec:cascade}

\subsection{Where forward differences enter Gaussian PPO}
\label{sec:prelim}

Flow-GRPO models reverse denoising as a sequence of Gaussian transitions \citep{liu2025flowgrpo,song2021sde}. Along a noise schedule $1=\sigma_0>\sigma_1>\cdots>\sigma_T=0$ with $\Delta\sigma_k=\sigma_{k+1}-\sigma_k<0$ and noise scale $a=0.7$, the state at step $k$ is a latent tensor $z_k\in\R^D$ ($D=65{,}536$ for $512^2$ images) and the denoiser predicts a velocity $v_\theta(z_k,t_k,c)$. One stochastic reverse step draws
\begin{equation}
z_{k+1}=\mu_\theta(z_k)+s_k\xi_k,\qquad \xi_k\sim\N(0,I_D),
\label{eq:sde}
\end{equation}
with mean $\mu_\theta(z_k)=\alpha_k z_k-c_k v_\theta(z_k,t_k,c)$, $\tau_k=a\sqrt{\sigma_k/(1-\tilde\sigma_k)}$, $s_k=\tau_k\sqrt{|\Delta\sigma_k|}$, $\alpha_k=1+\tau_k^2\Delta\sigma_k/(2\sigma_k)$, and $c_k=(1+\tau_k^2(1-\sigma_k)/(2\sigma_k))|\Delta\sigma_k|$ ($\tilde\sigma_0=\sigma_1$, $\tilde\sigma_k=\sigma_k$ for $k\ge 1$). Because $\tau_k\propto\sqrt{\sigma_k}$ near clean data while $c_k\propto|\Delta\sigma_k|$, $s_k$ shrinks much faster than $c_k$ at late steps; the final step to $\sigma_T=0$ is deterministic, leaving $K=T-1$ trained transitions.

Policy updates score each stored transition under its isotropic Gaussian log-density and penalize drift from the pretrained reference policy $\theta_{\mathrm{ref}}$. Averaging over the $D$ latent coordinates gives the per-dimension log-likelihood
\begin{equation}
\ell_\theta=-\frac{\|z_{k+1}-\mu_\theta(z_k)\|_2^2}{2Ds_k^2}-\log(s_k\sqrt{2\pi}).
\label{eq:logp}
\end{equation}
At each epoch, $G$ trajectories per prompt are sampled at rollout parameters $\theta_0$ and scored by a black-box reward to form group-centered, batch-normalized advantages $A_i$. With likelihood ratio $r=\exp(\ell_\theta-\ell_{\theta_0})$, PPO minimizes the clipped surrogate \citep{schulman2017ppo,shao2024deepseekmath}
\begin{equation}
\mathcal C(A,r)=\max\{-Ar,-A\,\operatorname{clip}(r,1-\clip,1+\clip)\},
\label{eq:ppo}
\end{equation}
together with a two-pass velocity penalty toward $\theta_{\mathrm{ref}}$,
\begin{equation}
\mathcal K_{\mathrm{ref},k}=\frac{\|\mu_\theta(z_k)-\mu_{\mathrm{ref}}(z_k)\|_2^2}{2D\tau_k^2}.
\label{eq:ref_penalty}
\end{equation}
Each rollout batch is split into two halves: Update~1 evaluates at $\theta=\theta_0$, and Update~2 at $\theta\neq\theta_0$.

Writing $d_k=\mu_\theta(z_k)-\mu_{\theta_0}(z_k)$ for the change in predicted mean on a stored sample $z_{k+1}=\mu_{\theta_0}(z_k)+s_k\xi_k$ exposes every forward subtraction in optimization. Expanding Eq.~\eqref{eq:logp} yields the exact log-ratio decomposition and straight-through estimator (STE) score gradient
\begin{align}
\ell_\theta-\ell_{\theta_0}
 &=\frac{\langle d_k,\xi_k\rangle}{Ds_k}-\frac{\|d_k\|_2^2}{2Ds_k^2},\nonumber\\
\stegrad_\theta\ell_\theta
 &=\widetilde J_\theta^\top\!\left(\frac{\xi_k}{Ds_k}-\frac{d_k}{Ds_k^2}\right),
\label{eq:four_terms}
\end{align}
where $\widetilde J_\theta$ denotes the STE backward Jacobian of the quantized mean. Equations~\eqref{eq:ref_penalty} and~\eqref{eq:four_terms} rely on subtracting two forward passes in three places: the quadratic log-ratio offset $-\|d_k\|_2^2/(2Ds_k^2)$, the score-gradient drift $-d_k/(Ds_k^2)$, and the reference difference $\mu_\theta-\mu_{\mathrm{ref}}$.

\subsection{Activation rounding inflates small updates}
\label{sec:rounding}

Matching rollout and training to the same deterministic W4A4 forward map makes $d_k=0$ on Update~1, but fails once Update~1 modifies the FP32 adapter weights and pushes internal activations across four-bit rounding thresholds.

\begin{lemma}[Non-uniform and correlated threshold jumps]
\label{lem:rounding}
Let $Q(x)=(Q_1(x_1),\dots,Q_n(x_n))$ apply scalar quantizers $Q_j$ with levels $q_{j,1}<\cdots<q_{j,M}$, thresholds $\tau_{j,1}<\cdots<\tau_{j,M-1}$, and jump heights $h_{j,m}=q_{j,m+1}-q_{j,m}>0$. For any random vector $X\in\R^n$ with arbitrary cross-coordinate correlation whose marginal densities $p_j$ are continuous at $\{\tau_{j,m}\}$, as $\|\delta\|_\infty\to 0$,
\begin{equation}
\begin{aligned}
\E[Q_j(X_j+\delta_j)-Q_j(X_j)]&=\kappa_{1,j}\delta_j+o(|\delta_j|),\\
\E\!\left[\|Q(X+\delta)-Q(X)\|_2^2\right]&=\sum_{j=1}^n \kappa_{2,j}|\delta_j|+o(\|\delta\|_1),
\end{aligned}
\label{eq:lemma_jump}
\end{equation}
with $\kappa_{1,j}=\sum_{m=1}^{M-1}h_{j,m}p_j(\tau_{j,m})$ and $\kappa_{2,j}=\sum_{m=1}^{M-1}h_{j,m}^2p_j(\tau_{j,m})$.
\end{lemma}

Whereas smooth maps vary by $O(\|\delta\|_2^2)$ in mean square, any discrete quantizer (including non-uniform E2M1 bins) crosses $\tau_{j,m}$ with probability $p_j(\tau_{j,m})|\delta_j|+o(|\delta_j|)$ and jumps by $\pm h_{j,m}$, giving $\kappa_{2,j}>0$ whenever thresholds meet the marginal support ($\kappa_{1,j}=1,\kappa_{2,j}=h$ on a grid of spacing $h$; proof in Appendix~\ref{app:proofs}). Cross-coordinate correlations leave Eq.~\eqref{eq:lemma_jump} intact; cascaded across W4A4 blocks and scaled by $(1-g)\delta v_u+g\delta v_c$ under guidance $g$, tiny adapter steps trigger large velocity jumps.

\begin{figure*}[t]
\centering
\includegraphics[width=0.94\textwidth]{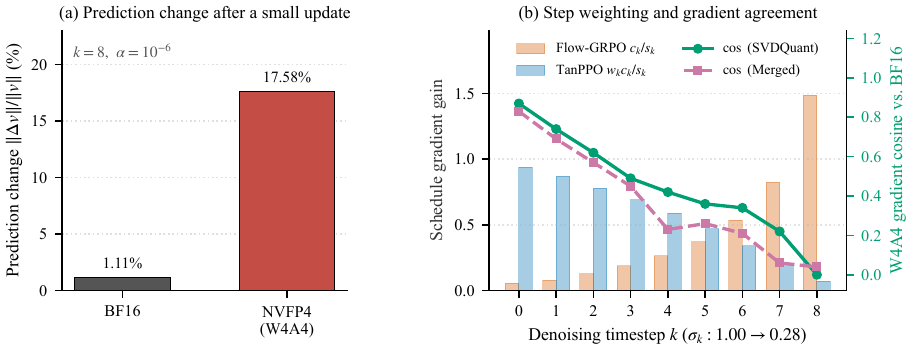}
\caption{Two obstacles to learning in FP4, measured on SD3.5-Medium. (a) A tiny adapter perturbation ($\alpha=10^{-6}$) changes the predicted velocity by $17.58\%$ in NVFP4 versus $1.11\%$ in BF16 at the final trained step ($k=8$). (b) Unweighted Flow-GRPO concentrates schedule gain $c_k/s_k$ onto late steps where W4A4 straight-through gradient cosine with BF16 drops near zero. TanPPO measures updates via a continuous tangent projection and shifts weight toward earlier steps.}
\label{fig:mechanism}
\end{figure*}

Dividing those jumps by $s_k^2$ corrupts Update~2 across all three forward differences. In Eq.~\eqref{eq:four_terms}, $-\|d_k\|_2^2/(2Ds_k^2)$ pulls the log-ratio below $-\clip$, clipping away negative-advantage samples while leaving positive ones unclipped; simultaneously, $-d_k/(Ds_k^2)$ injects the jump into the score gradient and $\mu_\theta-\mu_{\mathrm{ref}}$ distorts Eq.~\eqref{eq:ref_penalty}. On guided SD3.5-Medium at $k=8$, the Update~2 W4A4 log-ratio reaches $-0.383$, blocking all negative samples and inflating gradient norm to $13.8\times$ BF16 (Figure~\ref{fig:mechanism}a); even at $g=1$ on Qwen-Image-2.1-Turbo, the native-FP4 Update~2 log-ratio at $k=6$ reaches $-8\times 10^{-4}$ ($8\clip$).

Diagnostics isolate activation rounding rather than weight rounding or dynamic scale drift as the cause. Weight-only quantization on SD3.5-Medium keeps velocity-step norms at $1.02\times$ BF16 and Update~2 log-ratios at $-0.0116$ (vs.\ $-0.0106$ BF16), whereas freezing W4A4 dynamic activation micro-scales still leaves $9.41\times$ gradient inflation.

\subsection{Schedule gain versus backward fidelity}
\label{sec:schedule_obstacle}

Removing forward differences is still insufficient if the backward pass points in the wrong direction where the objective places its weight. At $\theta=\theta_0$, taking the expectation of the squared STE score gradient over $\xi_k\sim\N(0,I_D)$ yields
\begin{equation}
\E_{\xi_k}\|\stegrad_\theta\ell_{\theta_0}\|_2^2
=\frac{c_k^2}{D^2s_k^2}\left\|\widetilde J_{v,\theta_0}\right\|_F^2.
\label{eq:score_gain}
\end{equation}
Because $s_k\propto\sqrt{\sigma_k}$, the scalar gain $c_k/s_k$ rises $20.1\times$ ($0.031$ to $0.620$) across Qwen's seven trained steps and $26.1\times$ ($0.057$ to $1.487$) across SD3.5-Medium's nine steps, placing $93.3\%$ of unweighted squared gain on Qwen's final two steps and $90.7\%$ of measured squared BF16 gradient norm on SD3.5-Medium's final three.

Over those same late steps, four-bit straight-through gradients lose directional alignment with BF16 (Figure~\ref{fig:mechanism}b). On SD3.5-Medium, cosine similarity between W4A4 STE gradients and BF16 gradients drops from $0.87$ at high noise to $0.00$ at $k=8$ under SVDQuant, and from $0.83$ to $0.04$ under merged weights. Unweighted PPO thus spends most of its update budget where four-bit backpropagation is least reliable.

\section{TanPPO}
\label{sec:method}

TanPPO replaces all three quantized forward differences with single-pass continuous adapter derivatives and reweights the schedule toward high-fidelity steps.

\subsection{Linear score and adapter-space tangent gate}
\label{sec:tangent}

To remove rounded mean differences from the policy gradient, we replace the Gaussian log-density with a linear projection of the current W4A4 transition mean $\mu_4(\theta;z_{i,k})$ onto the realized rollout noise $\xi_{i,k}$:
\begin{equation}
S_{i,k}(\theta)=\frac{\langle\mu_4(\theta;z_{i,k}),\sg(\xi_{i,k})\rangle}{Ds_k},
\qquad g_{i,k}=\stegrad_\theta S_{i,k}(\theta),
\label{eq:score}
\end{equation}
where $\sg$ stops gradients. At $\theta=\theta_0$, $g_{i,k}$ equals the exact STE score gradient of Eq.~\eqref{eq:logp}. At $\theta\neq\theta_0$, differentiating $S_{i,k}$ drops the jump-corrupted drift term $-d_k/(Ds_k^2)$ from Eq.~\eqref{eq:four_terms}.

Because master LoRA parameters reside in FP32, their displacement $\Delta\theta=\theta-\theta_0$ from the rollout policy is exact. We measure each transition's policy change without a second forward pass via the directional derivative
\begin{equation}
u_{i,k}=\langle g_{i,k},\Delta\theta\rangle,\qquad
r_{\mathrm{tan},i,k}=\exp\!\left(\operatorname{clip}(u_{i,k},-5,5)\right).
\label{eq:tan_ratio}
\end{equation}
At Update~1, $\Delta\theta=0$ gives $r_{\mathrm{tan},i,k}=1$; on later updates, detached $r_{\mathrm{tan},i,k}$ drives PPO's detached sign-dependent mask (avoiding second derivatives and old-policy forwards),
\begin{align}
m_{i,k}=\mathbb I\big[&(A_i>0\ \wedge\ r_{\mathrm{tan},i,k}\leq1+\clip)\nonumber\\
 &\vee\ (A_i<0\ \wedge\ r_{\mathrm{tan},i,k}\geq1-\clip)\big].
\label{eq:mask}
\end{align}

\subsection{Target policy and symmetric step-size gating}
\label{sec:target}

Because $\|d_k\|_2^2/(2Ds_k^2)$ can scale linearly in $\|\Delta\theta\|_2$ under discrete thresholds (Lemma~\ref{lem:rounding}), $u_{i,k}$ is deliberately not a Taylor expansion of the discontinuous four-bit log-ratio; reproducing that quantized ratio would reinstate negative lockout. Instead, $u_{i,k}$ uses the STE backward graph to track the first-order score shift $\Delta S_\star=\langle\Delta\mu_\star,\xi\rangle/(Ds_k)$ of a smooth reference policy $\mu_\star(\theta)$ with shift $\Delta\mu_\star=\mu_\star(\theta)-\mu_\star(\theta_0)$ and per-dimension step KL $\mathrm{KL}_\star=\|\Delta\mu_\star\|_2^2/(2Ds_k^2)=O(\|\Delta\theta\|_2^2)$.

\begin{proposition}[Gaussian tangent fidelity and mask agreement]
\label{prop:tangent}
Fix $(z_k,\Delta\theta)$ with $s_k>0$ and fresh $\xi\sim\N(0,I_D)$. Let $\mu_\star$ have $L$-Lipschitz Jacobian $J_\star$ on $[\theta_0,\theta]$, and set $v=\widetilde J_\theta\Delta\theta$, $\widehat{\mathrm{KL}}_{\mathrm{tan}}=\|v\|_2^2/(2Ds_k^2)$, $\sigma_u=\sqrt{2\widehat{\mathrm{KL}}_{\mathrm{tan}}/D}$, and $\sigma_\star=\sqrt{2\mathrm{KL}_\star/D}$. Then $(u,\Delta S_\star)$ is zero-mean bivariate Gaussian with correlation $\rho=\cos(v,\Delta\mu_\star)$, root-mean-square error
\begin{equation}
\left(\E_\xi[(u-\Delta S_\star)^2]\right)^{1/2}
\le \frac{\|(\widetilde J_\theta-J_\star(\theta))\Delta\theta\|_2+\tfrac{L}{2}\|\Delta\theta\|_2^2}{Ds_k},
\label{eq:prop_bound}
\end{equation}
and for any threshold $\tilde\epsilon>0$, mask disagreement $\Delta_{\mathrm{mask}}(\tilde\epsilon)=\Pr_\xi(\mathbb I[u\le\tilde\epsilon]\neq\mathbb I[\Delta S_\star\le\tilde\epsilon])$ satisfies
\begin{equation}
\begin{aligned}
\Delta_{\mathrm{mask}}(\tilde\epsilon)
\le \min\Big\{&\Phi\!\left(-\tfrac{\tilde\epsilon}{\sigma_u}\right)+\Phi\!\left(-\tfrac{\tilde\epsilon}{\sigma_\star}\right),\\
&\frac{\arccos\rho}{\pi}+\left|\Phi\!\left(\tfrac{\tilde\epsilon}{\sigma_u}\right)-\Phi\!\left(\tfrac{\tilde\epsilon}{\sigma_\star}\right)\right|\Big\},
\end{aligned}
\label{eq:mask_bound}
\end{equation}
where $\Phi$ is the standard normal cumulative distribution.
\end{proposition}

Proposition~\ref{prop:tangent} (proved in Appendix~\ref{app:proofs}) scales as $1/(Ds_k)$ rather than $\|\xi\|_2/(Ds_k)$ and governs clipping fidelity across two regimes: when $\sigma_u,\sigma_\star\ll\tilde\epsilon$, false-positive clipping vanishes super-exponentially via $\Phi(-\tilde\epsilon/\sigma_u)$; when steps enter active clipping, mask disagreement is bounded directly by directional alignment $\rho$ and scale match $\sigma_u/\sigma_\star$.

Omitting the quadratic KL term means $r_{\mathrm{tan}}(u)=\exp(\operatorname{clip}(u,-5,5))$ is not a normalized likelihood ratio: for unclamped $u\sim\N(0,\sigma_u^2)$, $\E_\xi[\exp(u)]=\exp(\sigma_u^2/2)>1$. Nevertheless, clipping $r_{\mathrm{tan}}$ forms a symmetric radial restoring gate along $\Delta\theta$, whereas finite-difference Gaussian ratios collapse one-sidedly at high dimension $D$.

\begin{proposition}[Symmetric radial gating vs.\ ratio lockout]
\label{prop:gating}
For $\clip\in(0,1)$, set $\clip_+=\log(1+\clip)$ and $\clip_-=-\log(1-\clip)$.
(i)~For every realization $(z_k,\xi)$ and $u=\langle g,\Delta\theta\rangle$, the sign-balanced clipped update projection along $\Delta\theta$ satisfies
\begin{equation}
\begin{aligned}
&\frac{1}{2}\sum_{A\in\{\pm1\}}\!\langle A\,m(A,u)\,r_{\mathrm{tan}}(u)\,g,\Delta\theta\rangle\\
&\qquad = -\frac{|u|}{2}r_{\mathrm{tan}}(u)\,\mathbb I[u\notin[-\clip_-,\clip_+]]\le 0.
\end{aligned}
\label{eq:restoring}
\end{equation}
Under $u\sim\N(0,\sigma_u^2)$, active rates $\Pr_\xi(m(\pm1,u)=1)=\Phi(\clip_\pm/\sigma_u)$ decay symmetrically around $\widehat{\mathrm{KL}}_{\mathrm{tan}}=\frac{D}{2}\clip^2$.
(ii)~Under the exact smooth log-ratio $\ell_\star(\theta)-\ell_\star(\theta_0)=\Delta S_\star-\mathrm{KL}_\star\sim\N(-\mathrm{KL}_\star,\sigma_\star^2)$, whenever $\mathrm{KL}_\star>\clip$, negative survival $\Phi((\clip-\mathrm{KL}_\star)/\sigma_\star)\to 0$ while positive survival $\Phi((\clip+\mathrm{KL}_\star)/\sigma_\star)\to 1$ as $D\to\infty$.
\end{proposition}

\subsection{Single-pass contractions and regularization}
\label{sec:one_forward}

Computing per-sample directional derivatives $u_{i,k}$ requires no extra backward passes through the transformer. For a rank-$r$ LoRA adapter \citep{hu2022lora} with input $x_\ell$ and branch output $d_\ell(x_\ell)=\gamma x_\ell A_\ell^\top B_\ell^\top$, quantizer scales are detached in the backward graph, so examples in a microbatch do not mix. One backward pass on $\sum_i S_{i,k}$ exposes each adapted layer's saved inputs and output adjoints; contracting them per example recovers exact per-sample gradients $g_{i,k}$ and inner products $u_{i,k}$ to $2.9\times 10^{-11}$ against separate backward passes (Appendix~\ref{app:contractions}).

To eliminate both the second denoiser forward and the quantized difference $\mu_4(\theta)-\mu_4(\theta_{\mathrm{ref}})$ in Eq.~\eqref{eq:ref_penalty}, we penalize normalized adapter output energy directly on activations from the current pass:
\begin{equation}
\mathcal R_k=\frac{c_{\mathrm{reg}}}{2M\tau_k^2}
\sum_{\ell=1}^M
\frac{\MS(\gamma\,\sg(x_\ell)A_\ell^\top B_\ell^\top)}
{\max(\MS(\sg(y_\ell)),10^{-6})},
\label{eq:reg}
\end{equation}
where $M$ counts adapted projections and $\MS$ denotes the mean square over tensor entries. Here $y_\ell$ is the base projection output without the adapter branch in SVDQuant, and the quantized projection output in merged layouts. Because $\sg(x_\ell)$ and $\sg(y_\ell)$ are detached, $\mathcal R_k$ is smooth and quadratic in $(A_\ell,B_\ell)$; true functional drift from the pretrained model is audited offline in BF16.

\subsection{Schedule weighting and four-bit execution}
\label{sec:weight}

Proposition~\ref{prop:tangent} requires $\widetilde J_\theta$ to align with $J_\star(\theta)$ on the transitions that dominate optimization. To counter the $c_k/s_k$ explosion in Eq.~\eqref{eq:score_gain} and emphasize higher-noise steps where STE alignment holds, we weight step $k$ by
\begin{equation}
w_k=\kappa\,\sigma_k^2\frac{s_k}{c_k},\qquad
\kappa=\sqrt{\frac{\sum_{j=0}^{K-1}(c_j/s_j)^2}{\sum_{j=0}^{K-1}\sigma_j^4}},
\label{eq:wk}
\end{equation}
where $s_k/c_k$ cancels the scalar score gain, $\sigma_k^2$ prioritizes earlier denoising steps, and $\kappa$ preserves the root-mean-square scalar gain across the $K$ trained steps. On SD3.5-Medium, $w_k$ shifts $95.3\%$ of weighted squared scalar gain onto steps $0$--$5$. Accumulating over a microbatch of $B$ transitions gives the step-$k$ parameter gradient (Algorithm~\ref{alg:tanppo})
\begin{equation}
-\frac{w_k}{B}\sum_{i=1}^B \sg(A_i m_{i,k}r_{\mathrm{tan},i,k})\,g_{i,k}
+\beta\nabla_\theta\mathcal R_k.
\label{eq:tanppo_obj}
\end{equation}

\begin{algorithm}[t]
\caption{One rollout epoch of TanPPO}
\label{alg:tanppo}
\begin{algorithmic}[1]
\small
\STATE Set $\theta_0\leftarrow\theta$; sample $P\times G$ W4A4 trajectories and store step noises $\xi_{i,k}$.
\STATE Score black-box rewards, compute group advantages $A_i$, and split trajectories into optimizer batches.
\FOR{each optimizer batch (and optional inner passes)}
  \FOR{each microbatch and stochastic step $k$}
    \STATE Run the current W4A4 denoiser once to obtain $S_{i,k}$ and layer activations.
    \STATE Compute per-sample adapter gradients $g_{i,k}$ in one batched backward pass.
    \STATE Contract with $\theta-\theta_0$ to form $u_{i,k}$, detached ratios $r_{\mathrm{tan},i,k}$, and masks $m_{i,k}$.
    \STATE Accumulate the weighted gradient and in-pass regularizer in Eq.~\eqref{eq:tanppo_obj}.
  \ENDFOR
  \STATE Average gradients, clip global gradient norm, and step AdamW.
  \STATE Re-quantize $W+\gamma BA$ when using merged W4A4 projections.
\ENDFOR
\end{algorithmic}
\end{algorithm}

Quantized block projections execute W4A4 after a block-128 orthonormal Walsh--Hadamard rotation \citep{ashkboos2024quarot}, using NVFP4 (block-16 E2M1, dynamic E4M3 micro-scales, FP32 global scale) by default and OCP MXFP4 (block-32 E2M1, shared E8M0 exponent) in ablations. Every matched FP4 PPO baseline shares this rotation and $w_k$.

In the \emph{merged} layout used on physical Blackwell hardware, $W+\gamma BA$ is folded and re-quantized after each step so each layer runs one four-bit matrix product without side branches; adding $d_\ell-\sg(d_\ell)$ with $d_\ell=\gamma\sg(x_\ell)A_\ell^\top B_\ell^\top$ routes STE gradients to $(A_\ell,B_\ell)$ without altering forwards. In \emph{SVDQuant} \citep{li2025svdquant}, a frozen rank-32 BF16 residual accompanies the adapter for controlled ablations. Because adapters reside in the unrotated basis, checkpoints deploy folded into W4A4 or BF16.

\section{Experiments}
\label{sec:experiments}

We test three questions: (1)~physical Blackwell NVFP4 training and speedups on a 7B image transformer (Section~\ref{sec:qwen}); (2)~multi-reward controls and component ablations across formats and layouts (Sections~\ref{sec:sd35}--\ref{sec:ablations}); and (3)~direct transfer of merged physical NVFP4 training to video (Section~\ref{sec:video}).

\paragraph{Protocol and controls.}
We evaluate on 256 held-out image prompts and 128 held-out video prompts (disjoint from training) via deterministic Euler ODE sampling ($8$, $40$, and $20$ steps on Qwen, SD3.5-Medium, and Wan2.2) from paired noise seeds, reporting prompt-paired standard errors ($\pm$) and multi-seed means. Default epochs run two AdamW updates. Checkpoints are evaluated both in BF16 and in their training W4A4 format paired to the identically quantized base. Except for plain unweighted FP4 PPO, every FP4 control and BF16 reference shares $w_k$, and every FP4 control shares Hadamard rotation (Appendix~\ref{app:hyperparams}).

\begin{table}[t]
\caption{Qwen-Image-2.1-Turbo (7B) on 256 held-out prompts. Top: physical Blackwell NVFP4 kernels with merged adapters; both FP4 arms share Hadamard rotation and $w_k$. Bottom: simulated SVDQuant NVFP4 evaluated in BF16 (two seeds for TanPPO PickScore). Top and bottom panels use two separate 256-prompt held-out caches (pretrained bases $21.902$ vs.\ $22.726$ BF16; $21.743$ native FP4), each paired to its own base; Appendix~\ref{app:hyperparams} reports a single-cache re-evaluation alongside a 30-epoch BF16 reference.}
\label{tab:qwen}
\centering\scriptsize
\setlength{\tabcolsep}{2.4pt}
\begin{tabular}{@{}llccrr@{}}
\toprule
Setting & Method & Ep. & Eval & Score & Change \\
\midrule
\multirow{3}{*}{\shortstack[l]{Native NVFP4\\PickScore}}
 & FP4 PPO + weights & 10 & BF16 & $21.952$ & $+0.051\pm0.032$ \\
 & FP4 TanPPO & 30 & BF16 & $22.542$ & $\mathbf{+0.640\pm0.065}$ \\
 & FP4 TanPPO & 30 & FP4 & $22.505$ & $\mathbf{+0.762\pm0.065}$ \\
\midrule
\multirow{3}{*}{\shortstack[l]{SVDQuant\\PickScore}}
 & FP4 PPO pilot & 15 & BF16 & $22.706$ & $-0.020\pm0.025$ \\
 & FP4 TanPPO & 30 & BF16 & $23.466$ & $\mathbf{+0.740\pm0.043}$ \\
 & BF16 reference & 30 & BF16 & $23.357$ & $+0.631\pm0.047$ \\
\midrule
\multirow{2}{*}{\shortstack[l]{SVDQuant\\JPEG}}
 & FP4 TanPPO & 30 & BF16 & $-0.021$ & $\mathbf{+0.164\pm0.004}$ \\
 & BF16 reference & 30 & BF16 & $-0.021$ & $+0.164\pm0.004$ \\
\bottomrule
\end{tabular}
\end{table}

\subsection{Native NVFP4 training on Qwen-Image-2.1}
\label{sec:qwen}

Qwen-Image-2.1-Turbo \citep{wu2025qwenimage} tests whether a 7B guidance-free transformer ($g=1$, seven stochastic steps) can learn directly on physical four-bit Tensor Cores. All $224$ block linear projections execute in W4A4 and $128$ attention projections carry LoRA adapters. On an RTX Blackwell GPU, each projection runs a fused Triton kernel for block-128 Hadamard rotation, dynamic E4M3 micro-scaling, and E2M1 bit-packing followed by \texttt{scaled\_mm} NVFP4 matrix products, repacking weights each step.

On PickScore \citep{kirstain2023pickapic}, native merged NVFP4 TanPPO turns stalled W4A4 optimization into BF16-level learning (Table~\ref{tab:qwen}, top). At $g=1$ and learning rate $10^{-4}$, updates stay well inside $\clip=10^{-4}$: matched 30-epoch BF16 PPO keeps Update~2 log-ratios near $-1.3\times 10^{-5}$ and clips $0\%$ of transitions throughout. Native FP4 PPO still stalls because activation jumps shift its late-step Update~2 log-ratio to $-8\times 10^{-4}$, falsely blocking $13$--$19\%$ of negative transitions while corrupting the score gradient and reference penalty. On a shared 256-prompt cache against that BF16 run (Appendix~\ref{app:hyperparams}), native TanPPO matches BF16 at epoch 10 ($+0.36$ vs.\ $+0.36$, vs.\ $+0.07$ for native FP4 PPO) and epoch 30 ($+0.64$ vs.\ $+0.57$), recovering the initial FP4 drop in native deployment. Because the FP4 control already shares $w_k$ and rotation, this gain comes from $S_{i,k}$ and $\mathcal R_k$ removing rounded differences while $r_{\mathrm{tan}}$ preserves BF16's zero-clip behavior.

\begin{table}[t]
\caption{Wall-clock timings on the same NVIDIA Blackwell GPU. Top: mean rollout, full training epoch, and held-out denoising times (seconds). Matched native FP4 PPO retains the two-pass reference forward, separating physical NVFP4 speedup from single-pass regularization; speedups compare TanPPO against BF16 PPO (folded BF16 base for inference). Bottom: standalone full-transformer forward latency (milliseconds).}
\label{tab:speed}
\centering\scriptsize
\setlength{\tabcolsep}{2.6pt}
\begin{tabular}{@{}llrrrr@{}}
\toprule
Model & Stage & BF16 PPO & FP4 PPO & TanPPO & Speedup \\
\midrule
\multirow{3}{*}{\shortstack[l]{Qwen-2.1\\(7B)}}
 & Rollout / ep (s) & $102.0$ & $40.2$ & $40.0$ & $\mathbf{2.55\times}$ \\
 & Train epoch (s) & $442.0$ & $237.2$ & $235.7$ & $\mathbf{1.88\times}$ \\
 & 256-img eval (s) & $272.0$ & --- & $133.0$ & $\mathbf{2.05\times}$ \\
\midrule
\multirow{3}{*}{\shortstack[l]{Wan2.2\\(5B)}}
 & Rollout / ep (s) & $246.0$ & $165.6$ & $165.8$ & $\mathbf{1.48\times}$ \\
 & Train epoch (s) & $893.8$ & $664.6$ & $677.6$ & $\mathbf{1.32\times}$ \\
 & 128-vid denoise (s) & $862.8$ & --- & $533.0$ & $\mathbf{1.62\times}$ \\
\midrule
Qwen-2.1 & Forward (ms) & $1158.8$ & $647.3$ & $647.3$ & $1.79\times$ \\
Wan2.2 & Forward (ms) & $2024.8$ & $1400.2$ & $1400.2$ & $1.45\times$ \\
SD3.5-M & Forward (ms) & $513.7$ & $405.1$ & $405.1$ & $1.27\times$ \\
\bottomrule
\end{tabular}
\end{table}

Table~\ref{tab:speed} separates hardware kernel speedup from skipping the reference forward. Although matched native FP4 PPO executes the two-pass reference forward on every transition, it already accelerates full epochs by $1.86\times$ on Qwen and $1.34\times$ on Wan2.2 over BF16 PPO despite higher-precision checkpointed backward passes, VAE decoding, and reward scoring. Native TanPPO runs at nearly identical epoch speeds ($1.88\times$ and $1.32\times$): once merged NVFP4 makes no-grad forwards cheap, omitting the reference forward offsets $\mathcal R_k$'s FP32 local autograd and per-sample contractions. The speedups thus stem directly from physical NVFP4 kernels, which also accelerate 256-prompt Qwen inference by $2.05\times$ over folded BF16 ($2.22\times$ vs.\ unmerged BF16 LoRA).

Simulated SVDQuant runs on Qwen confirm multi-seed consistency and black-box reward parity on identical evaluation prompts (Table~\ref{tab:qwen}, bottom; Table~\ref{tab:deploy}). Across PickScore, JPEG compressibility, and near-ceiling PaddleOCR (base $0.942$ BF16, reaching $0.978$ BF16 and $0.981$ W4A4 vs.\ $0.980$ for BF16 PPO), four-bit TanPPO matches or slightly exceeds weighted BF16 PPO in both formats.

\begin{table*}[t]
\caption{Controlled three-reward comparison on SD3.5-Medium (256 held-out prompts, evaluated in BF16). Plain FP4 PPO uses merged NVFP4 without timestep weights or rotation; all other rows share exact schedule weights $w_k$, and SVDQuant FP4 rows also share block-128 Hadamard rotation. $S$ counts training seeds; $\pm$ gives prompt-paired standard error (pooled across seeds for PickScore; OCR multi-seed rows report the descriptive mean across runs evaluated on separate hosts).}
\label{tab:main}
\centering\small
\setlength{\tabcolsep}{6.5pt}
\begin{tabular}{@{}lllccrr@{}}
\toprule
Reward & Training method & Layout & Epochs & $S$ & Final reward & Change from base \\
\midrule
\multirow{4}{*}{PickScore}
 & Plain FP4 PPO & Merged & 20 & 1 & $16.724$ & $-4.838\pm0.101$ \\
 & FP4 PPO + weights + rotation & SVDQuant & 10 & 1 & $19.323$ & $-2.260\pm0.088$ \\
 & FP4 TanPPO & SVDQuant & 40 & 2 & $22.186$ & $\mathbf{+0.611\pm0.042}$ \\
 & BF16 reference & BF16 & 40 & 2 & $22.211$ & $+0.635\pm0.043$ \\
\midrule
\multirow{3}{*}{JPEG}
 & FP4 PPO + weights + rotation & SVDQuant & 20 & 1 & $-0.060$ & $+0.132\pm0.004$ \\
 & FP4 TanPPO & SVDQuant & 20 & 1 & $-0.011$ & $\mathbf{+0.180\pm0.004}$ \\
 & BF16 reference & BF16 & 40 & 1 & $-0.017$ & $+0.174\pm0.004$ \\
\midrule
\multirow{3}{*}{OCR}
 & FP4 PPO + weights + rotation & SVDQuant & 20 & 1 & $0.462$ & $-0.107\pm0.028$ \\
 & FP4 TanPPO & SVDQuant & 40 & 3 & $0.686$ & $\mathbf{+0.111}$ \\
 & BF16 reference & BF16 & 40 & 2 & $0.648$ & $+0.074$ \\
\bottomrule
\end{tabular}
\end{table*}

\subsection{Multi-reward controls on SD3.5-Medium}
\label{sec:sd35}

SD3.5-Medium \citep{esser2024sd3} tests strong guidance ($g=4.5$, learning rate $3\times 10^{-4}$, $337$ quantized projections, $191$ adapters, nine trained steps), where guidance amplifies velocity jumps, single-epoch updates enter active PPO clipping, and visual text rendering leaves wide headroom (base OCR near $0.57$).

Across PickScore, JPEG, and PaddleOCR, equipping standard FP4 PPO with $w_k$, Hadamard rotation, and SVDQuant still fails to prevent degradation (Table~\ref{tab:main}). While $w_k$ lifts 40-epoch BF16 PickScore gain from $+0.172$ (unweighted Flow-GRPO) to $+0.635$, matched FP4 PPO degrades PickScore within 10 epochs and OCR within 20. TanPPO clips a symmetric $4$--$13\%$ tail on both signs each epoch, matching two-seed weighted BF16 on PickScore (paired difference $-0.024\pm 0.025$), surpassing FP4 PPO on JPEG, and raising three-seed OCR by $+0.111$ (vs.\ $+0.074$ BF16).

\begin{table}[t]
\caption{Quantized W4A4 deployment on 256 held-out prompts (128 videos for Wan2.2). Each checkpoint is evaluated in its training four-bit format and paired against the identically quantized pretrained base. Unmarked rows use SVDQuant; merged rows fold adapters directly into W4A4 weights with no side branch.}
\label{tab:deploy}
\centering\scriptsize
\setlength{\tabcolsep}{2.8pt}
\begin{tabular}{@{}llrrr@{}}
\toprule
Model / Reward & Deployment format & Base & TanPPO & Gain \\
\midrule
Qwen PickScore & Native merged NVFP4 & $21.743$ & $22.505$ & $+0.762$ \\
Qwen PickScore & NVFP4 & $22.564$ & $23.395$ & $+0.831$ \\
Qwen JPEG & NVFP4 & $-0.180$ & $-0.021$ & $+0.159$ \\
SD3.5 PickScore & NVFP4 & $21.390$ & $22.009$ & $+0.619$ \\
SD3.5 OCR & NVFP4 & $0.526$ & $0.621$ & $+0.095$ \\
SD3.5 OCR & Merged NVFP4 & $0.491$ & $0.644$ & $+0.153$ \\
SD3.5 OCR & MXFP4 & $0.471$ & $0.654$ & $+0.182$ \\
Wan2.2 Aesthetic & Native merged NVFP4 & $5.148$ & $5.202$ & $+0.054$ \\
\bottomrule
\end{tabular}
\end{table}

Checkpoints trained with TanPPO retain their reward gains when deployed directly in W4A4 across quantization formats and adapter layouts (Table~\ref{tab:deploy}). On SD3.5-Medium OCR, both branch-free merged NVFP4 and block-32 OCP MXFP4 improve substantially over their four-bit baselines. Extending NVFP4 OCR training to 80 epochs ($160$ updates) raises W4A4 accuracy from $0.535$ to $0.783$ without late collapse. Offline BF16 drift on PickScore also stays bounded at $0.012$ at $k=8$, matching BF16 Flow-GRPO ($0.009$) versus $0.277$ for plain FP4 PPO.

\subsection{Testing the mechanism}
\label{sec:ablations}

\paragraph{Update fidelity, mask agreement, and schedule alignment.}
Direct probes along SD3.5-Medium training verify Propositions~\ref{prop:tangent}--\ref{prop:gating}. On steps $k\le 5$ ($95.3\%$ of weighted squared gain), correlation $\rho$ between $u_{i,k}$ and the BF16 score shift averages $0.84$, $0.85$, and $0.79$ at epochs $0$, $20$, and $40$, versus $0.38$, $0.30$, and $0.26$ for the FP4 finite-difference ratio, while $w_k$ lifts aggregate gradient cosine with BF16 from $0.025$ to $0.408$ under SVDQuant and from $0.098$ to $0.422$ under merged W4A4. Sweeping displacement scale $\|\Delta\theta\|_2=1.10\eta$ across $\eta\in[0.1,10]$ confirms threshold fidelity: at $k=0$, FP4 RMS $|u|$ scales from $7.2\times 10^{-7}$ to $3.4\times 10^{-5}<\clip$ over $\eta\in[0.1,3]$ with $0\%$ false-positive clipping ($1.00/1.00$ active rates in FP4 and BF16), reaching $0.81/0.81$ identically in FP4 and BF16 at $\eta=10$ ($\sigma_u=1.19\times 10^{-4}$). At $k=4$, $\rho$ stays $0.96$--$0.99$ over $\eta\in[0.1,1]$ with matching FP4 and BF16 active rates ($0.56/0.50$ at $\eta=0.3$; $0.50/0.50$ at $\eta=1$), whereas exact finite-difference PPO collapses one-sidedly to $1.00/0.19$ (and $1.00/0.00$ for $\eta\ge 3$). Neither component suffices alone: weighted FP4 PPO still fails across all three backbones, while setting $w_k=1$ inside TanPPO cuts SD3.5 PickScore gain to $+0.003\pm 0.044$ and 20-epoch JPEG gain from $+0.180$ to $+0.059$ (cancelling $c_k/s_k$ without $\sigma_k^2$ reaches $+0.164$).

\paragraph{Single-component reversions.}
Reverting one TanPPO replacement at a time on 20-epoch SD3.5-Medium OCR shows why all three forward-difference removals are required on strict rewards (Table~\ref{tab:ocr_components}). Restoring the Gaussian log-density score halves OCR gain; restoring the FP4 finite-difference ratio blocks $63\%$ of negative transitions and erodes BF16-deployed gain; and restoring the two-pass penalty $\mu_4(\theta)-\mu_4(\theta_{\mathrm{ref}})$ inflates penalty noise to $0.080$ and drives accuracy below base in both formats. On unmerged SVDQuant JPEG, where side branches limit forward speedups ($0.81\times$--$1.13\times$), reverting $\mathcal R_k$ also slows epochs by $1.59\times$ ($342$ to $544$~s), whereas merged W4A4 reaches $+0.165\pm 0.004$ in $316$~s. Running TanPPO in BF16 on PickScore reaches $+0.409\pm 0.032$ across two seeds (above $+0.172$ unweighted Flow-GRPO, below $+0.635$ weighted BF16 PPO): in smooth BF16, exact quadratic ratio damping and two-pass $\mathcal K_{\mathrm{ref},k}$ provide noise-free stabilization, whereas TanPPO trades both for single-pass surrogates that avoid FP4's threshold-jump distortion.

\begin{table}[t]
\caption{Controlled OCR single-component reversions on SD3.5-Medium (20-epoch checkpoints, 256 paired held-out prompts, shared protocol). Each deployment format is paired against its own pretrained baseline ($0.579$ BF16, $0.534$ NVFP4).}
\label{tab:ocr_components}
\centering\scriptsize
\setlength{\tabcolsep}{2.2pt}
\begin{tabular}{@{}lrr@{}}
\toprule
Variant & BF16-depl. & NVFP4-depl. \\
\midrule
TanPPO & $\mathbf{+0.126\pm0.027}$ & $\mathbf{+0.101\pm0.025}$ \\
\quad Revert $S_{i,k}$ to Gaussian log-density & $+0.063\pm0.024$ & $+0.053\pm0.024$ \\
\quad Revert $r_{\mathrm{tan}}$ to FP4 finite-diff.\ ratio & $+0.052\pm0.030$ & $+0.085\pm0.027$ \\
\quad Revert $\mathcal R_k$ to 2-pass ref.\ penalty & $-0.019\pm0.031$ & $-0.064\pm0.031$ \\
\bottomrule
\end{tabular}
\end{table}

\paragraph{Step-size gating under rollout reuse.}
Reusing each SD3.5-Medium OCR rollout for four inner passes (eight updates per epoch) tests Proposition~\ref{prop:gating}'s radial restoring gate at larger displacements from $\theta_0$. At $\beta=0$ (12 epochs, 96 updates), tangent clipping gates transitions symmetrically ($0.51/0.53$ active positive/negative rates), raising 16-prompt W4A4 OCR from $0.554$ to $0.782$ with $0.029$ offline BF16 drift; removing the clip mask while keeping $S_{i,k}$ and $w_k$ triggers $20$--$30\times$ gradient spikes, collapsing OCR to $0.013$ (drift $0.134$). Repeating four-pass reuse at $\beta=0.04$ across all 256 held-out prompts in BF16 (10 epochs, 80 updates), tangent gating gains $+0.071\pm 0.028$ ($0.58/0.59$ active rates) whereas unclipped updates lose $-0.388\pm 0.028$.

\subsection{Native NVFP4 video generation}
\label{sec:video}

To test whether the merged physical NVFP4 recipe transfers beyond images, we train Wan2.2-TI2V-5B \citep{wan2025wan} on Blackwell hardware to generate 17-frame $480\times 832$ videos against the black-box LAION aesthetic scorer \citep{schuhmann2022laion}. The model runs $9$ trained steps at guidance $g=5.0$ across $300$ quantized projections and $240$ LoRA adapters.

\begin{table}[t]
\caption{Native NVFP4 video RL on Wan2.2-TI2V-5B (128 held-out videos, $17\times480\times832$, LAION aesthetic score). All arms share $w_k$; both FP4 arms run merged physical NVFP4 kernels with Hadamard rotation. Finite-difference baselines use calibrated $\clip=10^{-2}$; TanPPO uses default $\clip=10^{-4}$. Changes pair against each precision's pretrained base ($5.290$ BF16, $5.148$ native FP4).}
\label{tab:video}
\centering\scriptsize
\setlength{\tabcolsep}{4pt}
\begin{tabular}{@{}lccrr@{}}
\toprule
Training method & Epochs & Eval & Score & Change \\
\midrule
FP4 PPO + weights & 10 & BF16 & $5.167$ & $-0.123\pm0.036$ \\
FP4 TanPPO & 15 & BF16 & $5.384$ & $\mathbf{+0.094\pm0.023}$ \\
FP4 TanPPO & 15 & FP4 & $5.202$ & $\mathbf{+0.054\pm0.028}$ \\
BF16 reference & 15 & BF16 & $5.421$ & $+0.131\pm0.034$ \\
\bottomrule
\end{tabular}
\end{table}

High guidance ($g=5.0$) and a $38.7\times$ gain rise require clip calibration for finite-difference PPO even in BF16 (Table~\ref{tab:video}). At $\clip=10^{-4}$, BF16 PPO incurs an Update~2 quadratic offset near $-1.8\times 10^{-2}$, blocking $34$--$38\%$ of negative samples and stalling. We therefore calibrate both finite-difference baselines to $\clip=10^{-2}$, where BF16 clips $6\%$ of transitions and learns cleanly over 15 epochs. Even with this $100\times$ wider band, native FP4 jumps push Update~2 log-ratios to $[-2.89,-0.20]$ and reference drift to $0.22$--$0.79$, degrading aesthetic score within 10 epochs (and losing $-1.651\pm 0.095$ on PickScore at $\clip=10^{-4}$). Eliminating the quadratic offset lets TanPPO keep $\clip=10^{-4}$ untouched, match BF16 within paired error ($-0.037\pm 0.031$), improve native FP4 deployment, and achieve the $1.48\times$ rollout, $1.32\times$ epoch, and $1.62\times$ denoising speedups in Table~\ref{tab:speed}.

\section{Related Work}
\label{sec:related}

\paragraph{Diffusion policy optimization.}
DDPO, Flow-GRPO, and DanceGRPO cast denoising as policy-gradient RL \citep{black2024ddpo,liu2025flowgrpo,xue2025dancegrpo}; MixGRPO shortens stochastic windows \citep{li2025mixgrpo}, and advantage-weighted matching uses regression updates \citep{xue2025awm}. Full-precision step regularizers such as GRPO-Guard, OP-GRPO, Flow-DPPO, and $\lambda$-Controlled GRPO \citep{wang2025grpoguard,opgrpo2026,flowdppo2026,lambdagrpo2026} rebalance noise-level variance; our matched FP4 baselines already include $w_k$ yet fail without forward-difference removal.

\paragraph{Low-precision diffusion and RL mismatch.}
SVDQuant and Walsh--Hadamard rotations preserve W4A4 generation \citep{li2025svdquant,ashkboos2024quarot} and serve here as forward primitives. FourTune optimizes four-bit denoisers via differentiable rewards \citep{fourtune2026,shen2025srpo,clark2024draft}, which exclude black-box OCR or compression, while Sol-RL filters rollouts in FP4 before regenerating training trajectories in BF16 \citep{solrl2026}. Language-model RL addresses rollout--trainer engine mismatch via quantized updates, calibrated clipping, or score centering \citep{quads2026,trace2026,marek2026scorecentering,han2026bias,dlc2026,calibratedclip2026,verlomni2026}; in equal-precision W4A4 diffusion RL, discrepancy vanishes at $\theta_0$ but returns on Update~2 via activation threshold jumps scaled by $1/s_k^2$, which TanPPO avoids in continuous adapter space.

\section{Conclusion}
\label{sec:conclusion}

Accurate four-bit generation does not make four-bit policy differences smooth. Once continuous adapter parameters move, activation rounding corrupts finite-difference ratios, score gradients, and two-pass reference penalties, while Gaussian scores concentrate weight on late steps where four-bit backward passes lose BF16 alignment. TanPPO replaces rounded forward differences with a first-order score derivative in continuous adapter space, regularizes adapter outputs in the same pass, and shifts schedule weight toward earlier steps. Across 7B Qwen-Image-2.1-Turbo, 2.5B SD3.5-Medium, and 5B Wan2.2-TI2V video, TanPPO turns direct W4A4 black-box RL into stable BF16-level improvement, delivering up to $1.88\times$ faster training epochs and $2.05\times$ faster inference on physical Blackwell NVFP4 hardware.

\section*{Impact Statement}
This paper presents methods for accelerating reinforcement learning post-training of diffusion models using four-bit arithmetic. Lowering the compute and energy cost of generative model alignment broadens research access, while sharing the established societal risks of image and video generation, including synthetic media misuse and amplification of reward-model biases.

\bibliography{refs}
\bibliographystyle{icml2027}

\clearpage
\appendix
\onecolumn

\section{Hyperparameter and Implementation Details}
\label{app:hyperparams}

Table~\ref{tab:hyperparams} lists sampling, batching, and optimization hyperparameters across all three diffusion backbones and reward functions. Shared parameterization, quantization, and consolidated evaluation details follow below.

\begin{table}[h]
\caption{Training and evaluation hyperparameters across backbones and rewards. $T$ denotes total denoising steps ($K=T-1$ stochastic training transitions; the final step to $\sigma_T=0$ is deterministic), $g$ is classifier-free guidance scale, $P\times G$ is prompts times rollouts per epoch, and $B$ is per-step microbatch size. Every default epoch performs two AdamW updates with noise scale $a=0.7$ and local regularizer scale $c_{\mathrm{reg}}=5.0$. Epoch entries list TanPPO / BF16 reference / matched FP4 PPO control.}
\label{tab:hyperparams}
\centering\footnotesize
\setlength{\tabcolsep}{2.5pt}
\begin{tabular}{@{}llcccccccc@{}}
\toprule
Backbone & Reward & Resolution & $T$ ($K$) & Eval ODE & CFG $g$ & $P{\times}G$ ($B$) & LR & Clip $\clip$ & $\beta$ / Epochs \\
\midrule
\multirow{4}{*}{Qwen-2.1-Turbo (7B)} & PickScore (native) & $512^2$ & $8$ ($7$) & $8$ & $1.0$ & $6{\times}16$ ($4$) & $10^{-4}$ & $10^{-4}$ & $0.01$ / $30,30\textsuperscript{a},10$ \\
 & PickScore (SVDQ) & $512^2$ & $8$ ($7$) & $8$ & $1.0$ & $6{\times}16$ ($4$)\textsuperscript{b} & $10^{-4}$ & $10^{-4}$ & $0.01$ / $30,30,15$ \\
 & JPEG (SVDQ) & $512^2$ & $8$ ($7$) & $8$ & $1.0$ & $6{\times}8$ ($4$) & $10^{-4}$ & $10^{-4}$ & $0.01$ / $30,30,{-}$ \\
 & OCR (SVDQ) & $512^2$ & $8$ ($7$) & $8$ & $1.0$ & $6{\times}8$ ($4$) & $10^{-4}$ & $10^{-4}$ & $0.04$ / $30,30,{-}$ \\
\midrule
\multirow{3}{*}{SD3.5-Medium (2.5B)} & PickScore & $512^2$ & $10$ ($9$) & $40$ & $4.5$ & $8{\times}24$ ($4$)\textsuperscript{c} & $3{\times}10^{-4}$ & $10^{-4}$ & $0.01$ / $40,40,10$ \\
 & JPEG & $512^2$ & $10$ ($9$) & $40$ & $4.5$ & $6{\times}8$ ($2$)\textsuperscript{d} & $3{\times}10^{-4}$ & $10^{-4}$ & $0.01$ / $20,40,20$ \\
 & OCR & $512^2$ & $10$ ($9$) & $40$ & $4.5$ & $6{\times}8$ ($4$)\textsuperscript{c} & $3{\times}10^{-4}$ & $10^{-4}$ & $0.04$ / $40,40,20$ \\
\midrule
Wan2.2-TI2V (5B) & Aesthetic (native) & $17{\times}480{\times}832$ & $10$ ($9$) & $20$ & $5.0$ & $4{\times}12$ ($4$) & $10^{-4}$ & $10^{-4}$\textsuperscript{e} & $0.10$ / $15,15,10$ \\
\bottomrule
\end{tabular}
\vspace{3pt}
\begin{flushleft}\footnotesize
\textsuperscript{a}Same-device Blackwell BF16 timing baseline ran 2 logged epochs ($442.0$~s/ep); full 30-epoch BF16 quality confirmation ran on the consolidated 256-prompt re-evaluation detailed below. \quad
\textsuperscript{b}The 15-epoch simulated FP4 PPO pilot used $P\times G = 6\times 8$. \quad
\textsuperscript{c}Two-pass reference-penalty and memory-constrained controls use $B=2$ with identical effective optimizer batch size $(P\times G)/2$. \quad
\textsuperscript{d}The 40-epoch BF16 JPEG reference used $B=4$. \quad
\textsuperscript{e}As detailed in Section~\ref{sec:video}, finite-difference baselines on Wan2.2 (BF16 reference and FP4 PPO control) use $\clip=10^{-2}$ calibrated so BF16 learns cleanly; TanPPO uses $\clip=10^{-4}$.
\end{flushleft}
\end{table}

\paragraph{Adapter parameterization and optimization.}
Across all three backbones, trainable LoRA adapters use rank $r=32$ and scaling $\alpha=64$ ($\gamma=\alpha/r=2.0$), initialized in FP32 with $A_\ell\sim\N(0,1/r^2)$ and $B_\ell=0$. Adapters attach to attention query, key, value, and output projections: $M=128$ adapted projections out of $224$ quantized block projections on Qwen-Image-2.1-Turbo (32 single-stream blocks), $M=191$ out of $337$ on SD3.5-Medium (24 dual-stream blocks), and $M=240$ out of $300$ on Wan2.2-TI2V-5B (30 spatiotemporal blocks). Patch, text, and timestep embeddings, final output heads, layer normalizations, attention dot products, backward matrix multiplications, and VAE decoders remain frozen in higher precision. Optimization uses AdamW with $(\beta_1,\beta_2)=(0.9,0.999)$, weight decay $10^{-4}$, $\epsilon_{\mathrm{Adam}}=10^{-8}$, global gradient norm clipping at $1.0$, and TF32 disabled. Within each rollout epoch, $P\times G$ trajectories are shuffled into microbatches of size $B$ and split into two equal halves, yielding Update~1 at $\theta=\theta_0$ and Update~2 at $\theta\neq\theta_0$.

\paragraph{Schedules, rewards, and consolidated evaluation accounting.}
Qwen-Image-2.1-Turbo uses its native eight-step sigma schedule, SD3.5-Medium uses Flow-GRPO's shifted Euler schedule (shift $3.0$), and Wan2.2-TI2V-5B uses flow shift $5.0$. Within each prompt group of size $G$, rewards are centered by the prompt-group mean, divided by the rollout-batch reward standard deviation plus $10^{-4}$, and clamped to $[-5,5]$. JPEG compressibility equals minus encoded byte length in kilobytes divided by $500$ at quality $95$; OCR uses Flow-GRPO's PaddleOCR scorer; Wan2.2 aesthetic reward averages LAION aesthetic scores across frames $0,5,11,16$. Native NVFP4 runs and wall-clock benchmarks execute on a single NVIDIA RTX Blackwell GPU (\texttt{sm\_120}) with gradient checkpointing enabled (retaining master weights on-GPU for per-step $W+\gamma BA$ folding uses $33.4$~GB vs.\ $15.0$~GB for BF16 LoRA during Qwen training and $24.5$~GB vs.\ $11.6$~GB on Wan2.2, whereas deployed merged W4A4 inference drops master weights); simulated quantization ablations on SD3.5-Medium and Qwen SVDQuant run on NVIDIA RTX 4090 GPUs. Held-out evaluations use 256 disjoint image prompts and 128 disjoint video prompts with paired per-prompt initial noise seeds ($777+i$ for prompt $i$). On the consolidated 256-prompt BF16 re-evaluation comparing native Blackwell Qwen checkpoints directly against a matched 30-epoch BF16 PPO reference (pretrained base $21.889$), native FP4 PPO gains $+0.068\pm 0.031$ at epoch 10, whereas native FP4 TanPPO gains $+0.356\pm 0.039$ at epoch 10, $+0.561\pm 0.056$ at epoch 20, and $+0.643\pm 0.064$ at epoch 30, matching BF16 PPO at $+0.358\pm 0.042$ (epoch 10), $+0.413\pm 0.050$ (epoch 20), and $+0.569\pm 0.056$ (epoch 30). Single-seed uncertainties report $\bar\delta\pm\operatorname{sd}(\delta_i)/\sqrt{n}$ over prompt-level paired differences $\delta_i$; pooled multi-seed uncertainties average $\delta_i$ across seeds per prompt before computing the standard error across the $n$ prompts.

\section{Theoretical Derivations and Per-Sample Contractions}
\label{app:proofs}

\paragraph{Proof of Lemma~\ref{lem:rounding}.}
Fix coordinate $j\in\{1,\dots,n\}$ and take $0<\delta_j<\min_m(\tau_{j,m+1}-\tau_{j,m})$, so adding $\delta_j$ crosses at most one threshold. Then $Q_j(X_j+\delta_j)-Q_j(X_j)=\sum_{m=1}^{M-1}h_{j,m}\mathbb I[\tau_{j,m}-\delta_j\le X_j<\tau_{j,m}]$. Because these intervals are pairwise disjoint, their indicators are orthogonal, so $(Q_j(X_j+\delta_j)-Q_j(X_j))^2=\sum_{m=1}^{M-1}h_{j,m}^2\mathbb I[\tau_{j,m}-\delta_j\le X_j<\tau_{j,m}]$. Continuity of $p_j$ at $\tau_{j,m}$ gives $\Pr(\tau_{j,m}-\delta_j\le X_j<\tau_{j,m})=\int_{\tau_{j,m}-\delta_j}^{\tau_{j,m}}p_j(x)\,dx=p_j(\tau_{j,m})\delta_j+o(\delta_j)$; an identical expansion on $[\tau_{j,m},\tau_{j,m}+|\delta_j|)$ with sign $-h_{j,m}$ holds for $\delta_j<0$, yielding the first line of Eq.~\eqref{eq:lemma_jump} and $\E[(Q_j(X_j+\delta_j)-Q_j(X_j))^2]=\kappa_{2,j}|\delta_j|+o(|\delta_j|)$. Summing over $j=1,\dots,n$ by linearity of expectation (requiring no independence across coordinates of $X$) yields the second line of Eq.~\eqref{eq:lemma_jump}.\hfill$\square$

\paragraph{Proof of Proposition~\ref{prop:tangent}.}
Write $\Delta\mu_\star=\mu_\star(\theta)-\mu_\star(\theta_0)=\int_0^1 J_\star(\theta_0+t\Delta\theta)\Delta\theta\,dt$. Since $J_\star$ is $L$-Lipschitz in operator norm on $[\theta_0,\theta]$,
\begin{equation}
\|J_\star(\theta)\Delta\theta-\Delta\mu_\star\|_2
\le \int_0^1 \|J_\star(\theta)-J_\star(\theta_0+t\Delta\theta)\|_{\mathrm{op}}\|\Delta\theta\|_2\,dt
\le \int_0^1 L(1-t)\|\Delta\theta\|_2^2\,dt
=\frac{L}{2}\|\Delta\theta\|_2^2.
\end{equation}
For fixed $(v,\Delta\mu_\star)$ and $\xi\sim\N(0,I_D)$, $(u,\Delta S_\star)=(\langle v,\xi\rangle,\langle\Delta\mu_\star,\xi\rangle)/(Ds_k)$ is zero-mean bivariate Gaussian with variances $\sigma_u^2=\|v\|_2^2/(D^2s_k^2)=2\widehat{\mathrm{KL}}_{\mathrm{tan}}/D$, $\sigma_\star^2=\|\Delta\mu_\star\|_2^2/(D^2s_k^2)=2\mathrm{KL}_\star/D$, and correlation $\rho=\cos(v,\Delta\mu_\star)$. Moreover, $u-\Delta S_\star=\langle v-\Delta\mu_\star,\xi\rangle/(Ds_k)\sim\N(0,\|v-\Delta\mu_\star\|_2^2/(D^2s_k^2))$, so $(\E_\xi[(u-\Delta S_\star)^2])^{1/2}=\|v-\Delta\mu_\star\|_2/(Ds_k)$, and the triangle inequality through $J_\star(\theta)\Delta\theta$ gives Eq.~\eqref{eq:prop_bound}.

For Eq.~\eqref{eq:mask_bound}, let $Z_1=u/\sigma_u$, $Z_2=\Delta S_\star/\sigma_\star$, $a=\tilde\epsilon/\sigma_u>0$, and $b=\tilde\epsilon/\sigma_\star>0$. First, by the union bound, $\Pr(\mathbb I[Z_1\le a]\neq\mathbb I[Z_2\le b])\le\Pr(Z_1>a)+\Pr(Z_2>b)=\Phi(-a)+\Phi(-b)$. Second, by the $L^1$ triangle inequality,
\begin{equation}
\E\big|\mathbb I[Z_1\le a]-\mathbb I[Z_2\le b]\big|
\le \E\big|\mathbb I[Z_1\le a]-\mathbb I[Z_2\le a]\big|+\E\big|\mathbb I[Z_2\le a]-\mathbb I[Z_2\le b]\big|.
\end{equation}
Monotonicity of $t\mapsto\mathbb I[Z_2\le t]$ gives $\E|\mathbb I[Z_2\le a]-\mathbb I[Z_2\le b]|=|\Phi(a)-\Phi(b)|$. For the first term, write $f(a)=\Pr(\mathbb I[Z_1\le a]\neq\mathbb I[Z_2\le a])=2[\Phi(a)-\Phi_2(a,a;\rho)]$, where $\Phi_2(\cdot,\cdot;\rho)$ is the standard bivariate normal CDF. Differentiating for $a\ge 0$ yields $f'(a)=2\phi(a)[1-2\Phi(a\sqrt{(1-\rho)/(1+\rho)})]\le 0$ since $a\sqrt{(1-\rho)/(1+\rho)}\ge 0$. Thus $f(a)\le f(0)=\frac{\arccos\rho}{\pi}$ by Sheppard's orthant theorem. Taking the minimum of the two bounds yields Eq.~\eqref{eq:mask_bound}.\hfill$\square$

\paragraph{Proof of Proposition~\ref{prop:gating}.}
For part~(i), note $\langle g,\Delta\theta\rangle=u$, $r_{\mathrm{tan}}(u)>0$, and $-\clip_-<0<\clip_+$. Adding the $A=+1$ and $A=-1$ projections gives $\frac{1}{2}u\,r_{\mathrm{tan}}(u)(\mathbb I[u\le\clip_+]-\mathbb I[u\ge-\clip_-])$. On $[-\clip_-,\clip_+]$, both indicators equal $1$ so the difference is $0$; on $(\clip_+,\infty)$, it equals $-\frac{1}{2}u\,r_{\mathrm{tan}}(u)<0$; on $(-\infty,-\clip_-)$, it equals $\frac{1}{2}u\,r_{\mathrm{tan}}(u)<0$, establishing Eq.~\eqref{eq:restoring} pointwise. Under $u\sim\N(0,\sigma_u^2)$, $\Pr(m(+1,u)=1)=\Pr(u\le\clip_+)=\Phi(\clip_+/\sigma_u)$ and $\Pr(m(-1,u)=1)=\Pr(u\ge-\clip_-)=\Phi(\clip_-/\sigma_u)$, where $\clip_\pm/\sigma_u\approx\clip\sqrt{D/(2\widehat{\mathrm{KL}}_{\mathrm{tan}})}$ transitions at $\widehat{\mathrm{KL}}_{\mathrm{tan}}=\frac{D}{2}\clip^2$ (moreover, completing the Gaussian square for unclamped $e^u$ yields per-sign expectations $\E[\pm u e^u m(\pm1,u)]=e^{\sigma_u^2/2}[\pm\sigma_u^2\Phi((\clip_\pm\mp\sigma_u^2)/\sigma_u)-\sigma_u\phi((\clip_\pm\mp\sigma_u^2)/\sigma_u)]=-\sigma_u\phi(\clip/\sigma_u)+O(\sigma_u^2)<0$ across $\clip<\sigma_u\le 0.8$). For part~(ii), $\ell_\star(\theta)-\ell_\star(\theta_0)=\Delta S_\star-\mathrm{KL}_\star\sim\N(-\mathrm{KL}_\star,2\mathrm{KL}_\star/D)$, so $(\pm\clip\mp(-\mathrm{KL}_\star))/\sigma_\star=(\mathrm{KL}_\star\pm\clip)\sqrt{D/(2\mathrm{KL}_\star)}$ diverges to $-\infty$ on $A<0$ and $+\infty$ on $A>0$ whenever $\mathrm{KL}_\star>\clip$ as $D\to\infty$ (using $\log(1\pm\clip)=\pm\clip+O(\clip^2)$).\hfill$\square$

\paragraph{Exact per-sample LoRA contractions.}
\label{app:contractions}
In column-vector form, layer $\ell$ contributes $d_\ell(x)=\gamma B_\ell A_\ell x$. Let $h_{i,t}=A_\ell x_{i,t}\in\R^r$ denote the low-rank hidden activation and $e_{i,t}=\partial(\sum_j S_{j,k})/\partial d_{\ell,i,t}\in\R^{d_{\mathrm{out}}}$ denote the backpropagated output adjoint at token $t$ of sample $i$ (under classifier-free guidance, conditional and unconditional branches for sample $i$ sum into the same per-sample contraction). Because detached quantizer scales prevent cross-sample mixing in the backward graph, $e_{i,t}=\partial S_{i,k}/\partial d_{\ell,i,t}$ holds exactly, yielding
\begin{equation}
g_{B_\ell,i}=\gamma\sum_t e_{i,t}h_{i,t}^\top,\qquad
g_{A_\ell,i}=\gamma\sum_t (B_\ell^\top e_{i,t})x_{i,t}^\top,\qquad
u_{i,k}=\sum_{\ell=1}^M\left(\langle g_{A_\ell,i},\Delta A_\ell\rangle_F+\langle g_{B_\ell,i},\Delta B_\ell\rangle_F\right).
\end{equation}
Weighting $(g_{A_\ell,i},g_{B_\ell,i})$ by the detached scalars $-w_k A_i m_{i,k}r_{\mathrm{tan},i,k}/B$ accumulates Eq.~\eqref{eq:tanppo_obj} in one backward pass.

\clearpage
\section{Qualitative Examples}
\label{app:qualitative}

\begin{figure}[!htbp]
\centering
\includegraphics[width=0.80\textwidth]{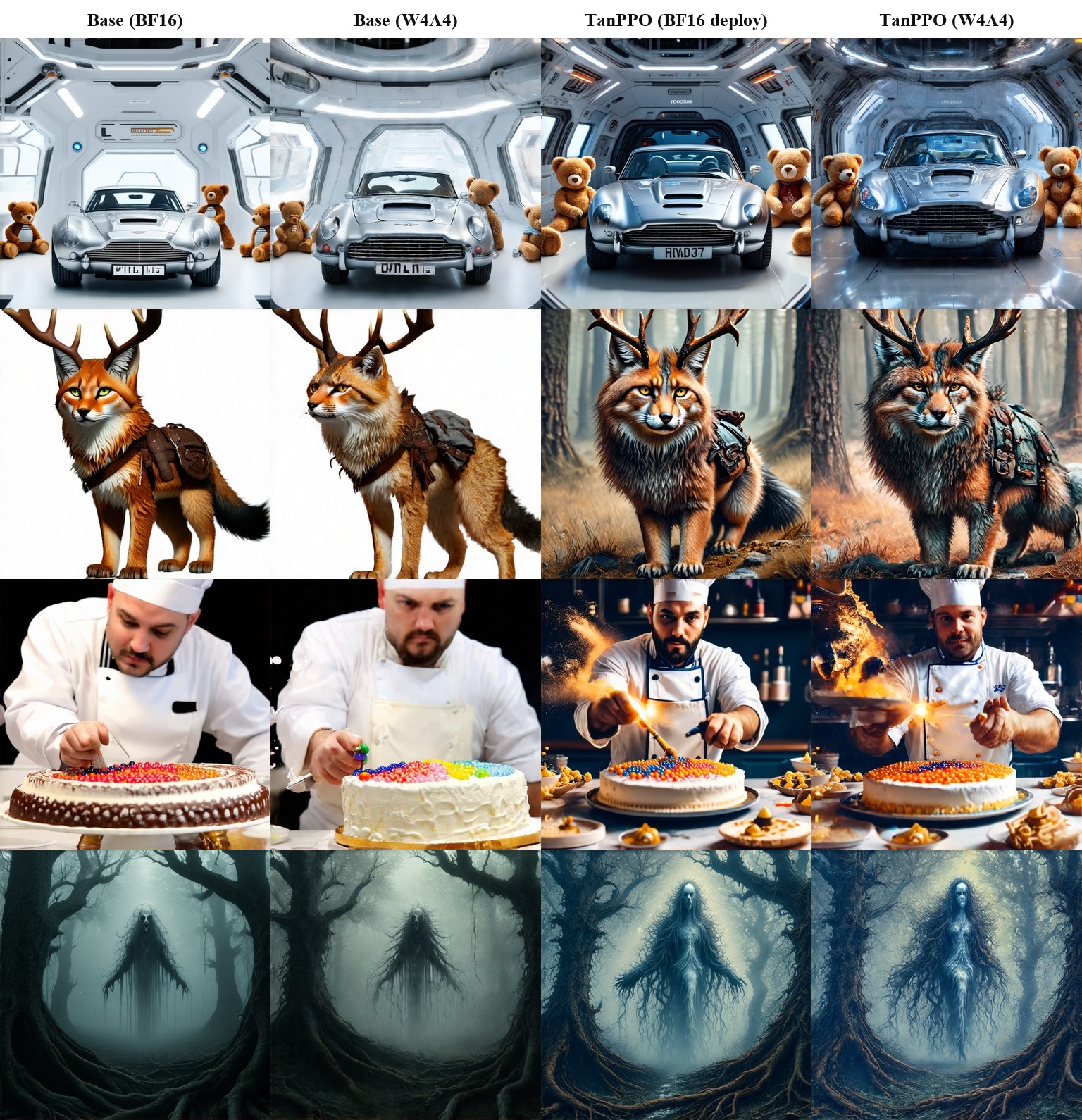}
\caption{Paired held-out generations on SD3.5-Medium (40-step deterministic ODE, guidance scale $g=4.5$) comparing the pretrained model and the 40-epoch NVFP4 TanPPO policy under both BF16 and W4A4 deployment. Within each row, all four images share the exact same held-out prompt and initial noise seed. Prompts from top to bottom: (1) \emph{``sci-fi white room, teddy bears looking at a aston martin db5, silver car, studio lighting, inside space station with windows''}; (2) \emph{``4k hyperdetailed vibrant fluffy friendly anthropomorphic lynx with antlers, standing, full body, medieval, adventurer, dnd, rpg, rustic, nature, fantasy''}; (3) \emph{``a chef shooting marbles at a cake''}; (4) \emph{``an image of a misty forest at night, with gnarled trees and twisted roots\dots\ ghostly apparition that appears to be hovering or floating in mid-air\dots''}. Training directly in four bits improves lighting, texture, and scene composition while preserving these gains under W4A4 deployment.}
\label{fig:qualitative}
\end{figure}

Figure~\ref{fig:qualitative} displays paired held-out generations on SD3.5-Medium before and after 40 epochs of W4A4 TanPPO PickScore training, evaluated from identical initial noise seeds under both BF16 and four-bit W4A4 deployment.

\end{document}